\documentclass[letterpaper, 10pt, conference]{ieeeconf}
\IEEEoverridecommandlockouts   % \thanks を使うので必要
\usepackage{cite}
\usepackage{amsmath,amssymb,amsfonts,mathtools}
\usepackage{bm}
\usepackage{graphicx}
\usepackage{subcaption}
\usepackage{textcomp}
\usepackage{xcolor}
\usepackage{booktabs}
\usepackage{multirow}
\usepackage[hidelinks]{hyperref}
\usepackage{url}
\usepackage{algorithm}
\usepackage{algpseudocode}   % プリアンブルに追加

\def\BibTeX{{\rm B\kern-.05em{\sc i\kern-.025em b}\kern-.08em
    T\kern-.1667em\lower.7ex\hbox{E}\kern-.125emX}}

\begin{document}

% ===== Title =====
\title{\LARGE \bf DiffSAM: Differentiable Simulation with Slack-Enabled Artificial Muscles for Co-Designing Musculoskeletal Robots}

% ===== Authors: submission version (double-blind) =====
% \author{Anonymous Author(s)%
% \thanks{Affiliations and acknowledgments are omitted for double-blind review.}%
% }

% --- Camera-ready version (replace the block above after acceptance) ---
\author{Hiroaki Tanaka$^{1*}$, Tomohiko Jimbo$^{1}$, and Yoshihiro Mizuno$^{1}$%
\thanks{$^{1}$All authors are with Toyota Central R\&D Labs., Inc.,
Nagakute, Aichi, Japan {\tt\small Hiroaki.Tanaka.gm@mosk.tytlabs.co.jp}}%
}

\maketitle

% ===== Abstract (drafted from the original text; please refine) =====
\begin{abstract}
Musculoskeletal robots can be designed to be slender and lightweight while producing large instantaneous power by exploiting elastic energy. 
This requires the co-design of motor control and body structure that governs the elastic energy. 
However, existing gradient-based co-design methods for elastic actuators assume differentiable elastic forces and cannot directly handle the non-smooth tension caused by muscle slack. 
Consequently, muscle slack has typically been treated as a condition to avoid rather than a design freedom to exploit. 
In this study, we treat muscle slack as a design freedom in the co-design of musculoskeletal robots.
To enable gradient-based optimization while permitting slack transitions, we develop ``DiffSAM'', a differentiable simulator for slack-enabled artificial muscles.
To the best of our knowledge, this is the first co-design framework for musculoskeletal robots that explicitly permits muscle slack. 
We evaluate our framework on a throwing task using a 1-DoF link driven by two antagonistic muscles. 
The numerical results show that allowing muscle slack improves the throwing distance through modulation of the joint stiffness. 
Moreover, when the design space of the body structure is expanded, an anterior-posterior asymmetric structure emerges and further enhances this stiffness modulation.
\end{abstract}

% \begin{IEEEkeywords}
% musculoskeletal robot, series elastic actuator, differentiable simulation,
% co-design, explosive motion
% \end{IEEEkeywords}

% ===== Section 1 =====
\section{Introduction}
\label{sec:intro}

The rapid progress of robotics has increased the demand for replacing human labor with robots. 
In confined-space tasks, such as automobile body assembly, robots are required to combine a slender structure with the instantaneous high-power output needed for mounting parts.
However, conventional industrial robots are often built with large-diameter electric motors and high-reduction-ratio gearboxes in order to obtain large torque.  
This design makes the robot bulky and limits its application to environments where a sufficient workspace can be secured. 

In contrast to industrial robots, the human arm is slender, yet can exert large instantaneous power. 
In the musculoskeletal system, the muscle tension is transmitted to the skeleton through a tendon.
Because such a tendon-driven structure does not require actuators to be placed directly on the joint axes, the distal part of the arm can be made slender and lightweight~\cite{nazma2012tendon}. 
Moreover, by exploiting the elastic energy of muscles and tendons, humans achieve high performance in explosive motion, such as throwing and striking~\cite{roach2013elastic}.

To exploit these properties of the musculoskeletal system, musculoskeletal robots have been developed~\cite{asano2017design,hosoda2012anthropomorphic}. 
The artificial muscles driving these robots qualitatively reproduce the viscoelasticity of muscles. 
By arranging the artificial muscles similar to the musculoskeletal structure, the actuators can be concentrated on the trunk side, making the distal part of the arm slender and lightweight.
On the other hand, the output power and elasticity of artificial muscles differ from those of biological muscles. 
Hence, the human-like muscle arrangement is not necessarily optimal for musculoskeletal robots. 
In particular, in high-power motions, it is often difficult to meet the required power with the electric motor alone, and it becomes important to utilize the elastic energy. 
Therefore, it is necessary to simultaneously optimize not only the motor control but also the body structure that governs the elastic energy.

\begin{figure}[t]
    \centering
    \includegraphics[width=\columnwidth]{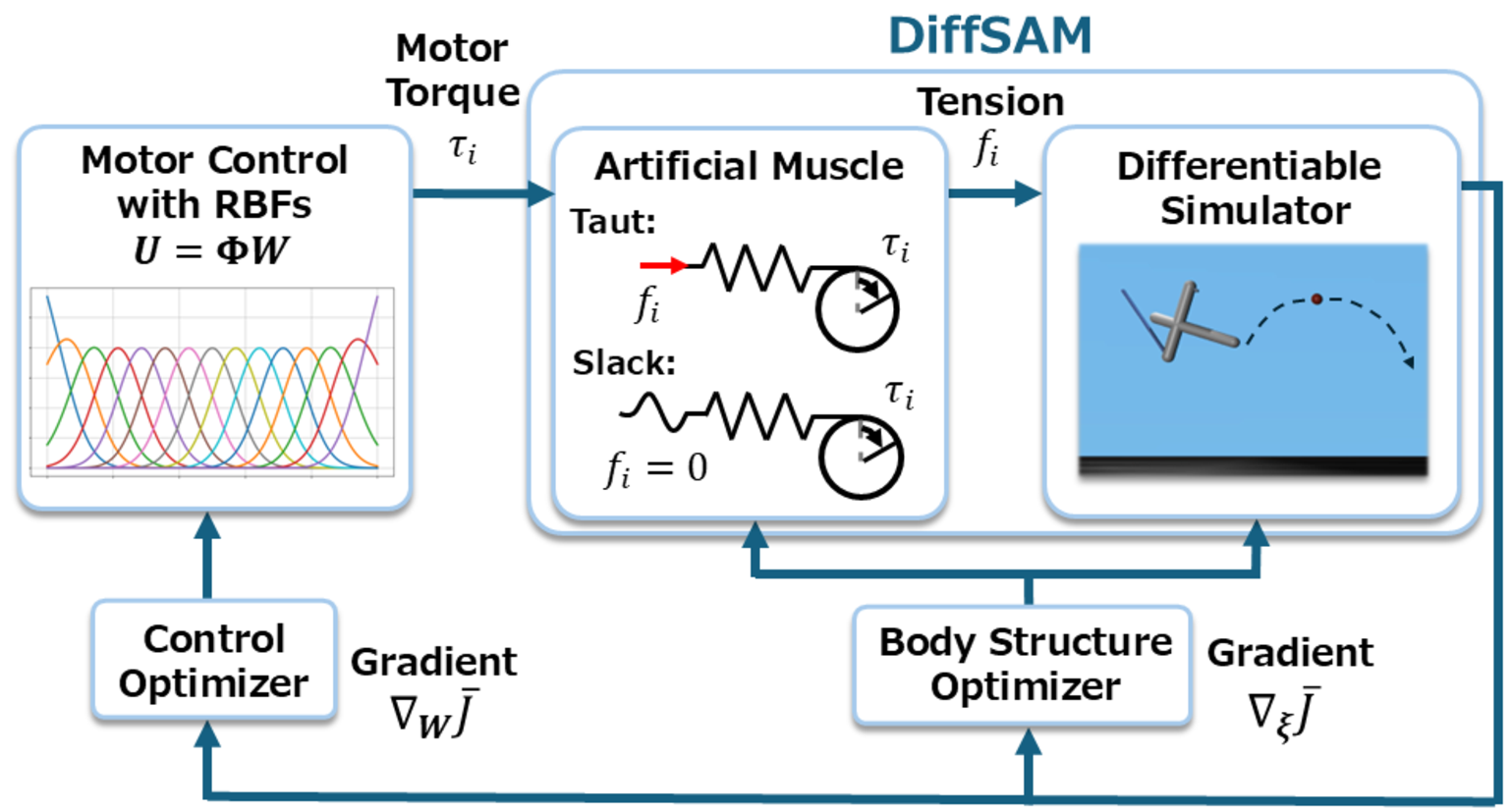}
    
    \caption{DiffSAM: Differentiable simulation with slack-enabled artificial muscles for co-designing musculoskeletal robots. 
    Motor control inputs torque into model of slack-enabled artificial muscle. 
    Then, tension is fed into differentiable simulator. 
    To optimize body structure and motor control, DiffSAM computes gradient information.}
    \label{fig:scheme}

\end{figure}

To address this problem, researchers have proposed co-design methods that simultaneously optimize motor control and body structure for musculoskeletal robots. 
Geijtenbeek et al. optimized the walking control and muscle arrangement of a bipedal musculoskeletal model using a black-box optimization method~\cite{geijtenbeek2013flexible}. 
Kawaharazuka et al. formulated the tendon arrangement as a multi-objective optimization problem, and
obtained Pareto solutions between force and velocity~\cite{kawaharazuka2024design}. 
Although these studies demonstrate that advancements in optimization techniques can resolve bottlenecks in musculoskeletal robot design, they do not address design optimization that exploits elastic energy. 

Actuators that combine an electric motor and a spring, including series elastic artificial muscles, are referred to as elastic actuators. 
When the structure and motor control of an elastic actuator are co-designed, a high-dimensional torque trajectory must be optimized so as to satisfy the output constraints of the motor; gradient-based optimization is therefore adopted. 
Such optimization of elastic actuators reduces the peak torque and energy consumption by exploiting the elastic energy~\cite{nieto2019minimizing,vivas2023minimizing}. 
Most of these methods focus on systems in which the elastic force is differentiable, so that gradient information can be computed. 
Conversely, in musculoskeletal robots the tension term exhibits non-differentiable points owing to muscle slack, so that the gradient cannot be computed. 
Consequently, muscle slack has been regarded as a limitation to avoid rather than a design freedom to exploit.
Furthermore, in contrast to a simple elastic actuator, a musculoskeletal robot has multiple motors and springs per joint, which makes the equations of motion (EoM) complicated. 
For this reason, a physics simulator that systematically computes the EoM is more suitable for the optimization of musculoskeletal robots.

Automatic differentiation is widely used to compute the gradient required for training neural networks~\cite{baydin2018automatic}. 
It expands a computational graph according to the chain rule and computes the gradient by traversing the local gradients of each operation on the graph. 
Automatic differentiation has been applied not only to neural networks but also to differentiable simulation that provides gradients with respect to simulation parameters~\cite{newbury2024review}. 
Differentiable simulation can compute gradients even for non-differentiable dynamics, such as contact, if stable gradient propagation is ensured.
This property also applies to the tension term.
That is, gradients can be propagated across slack transitions if the tension model preserves stable gradient propagation.

Therefore, we ask whether muscle slack can be intentionally exploited as a
design freedom in the co-design of musculoskeletal robots.
To investigate this idea, we develop a differentiable simulator
for slack-enabled artificial muscles and evaluate it in a
1-DoF throwing task with two antagonistic muscles.
Our contributions are summarized as follows:

\begin{itemize}
  \setlength{\itemsep}{2pt}
  \setlength{\parskip}{0pt}
  \setlength{\topsep}{3pt}

  \item \textbf{Slack as a design freedom:}
  We formulate muscle slack as a design freedom in the co-design of body
  structure and motor control.

  \item \textbf{DiffSAM:}
  Because the existing differentiable simulators~\cite{deepmind2026mujoco_mjx,newtoncontributors2025newton,werling2021nimble} do not support the simulation of series elastic systems, we extend the differentiable simulator with a slack-enabled artificial muscle. 
  This extended simulator, called ``DiffSAM'', provides stable gradient information
  across slack transitions and enables gradient-based co-design (Fig.~\ref{fig:scheme}). 
  To the best of our knowledge, this is the first co-design framework for musculoskeletal robots that explicitly permits slack transitions.

  \item \textbf{Design insight from slack:}
 We show that the optimized structure uses muscle slack to modulate the joint stiffness, thereby improving the task performance.
  With increased freedom in the body structure, an anterior-posterior asymmetric structure emerges and further enhances this stiffness modulation.
\end{itemize}

% ===== Section 2 =====
\newpage
\begin{figure}[t]
    \centering
    \includegraphics[width=1.0\columnwidth]{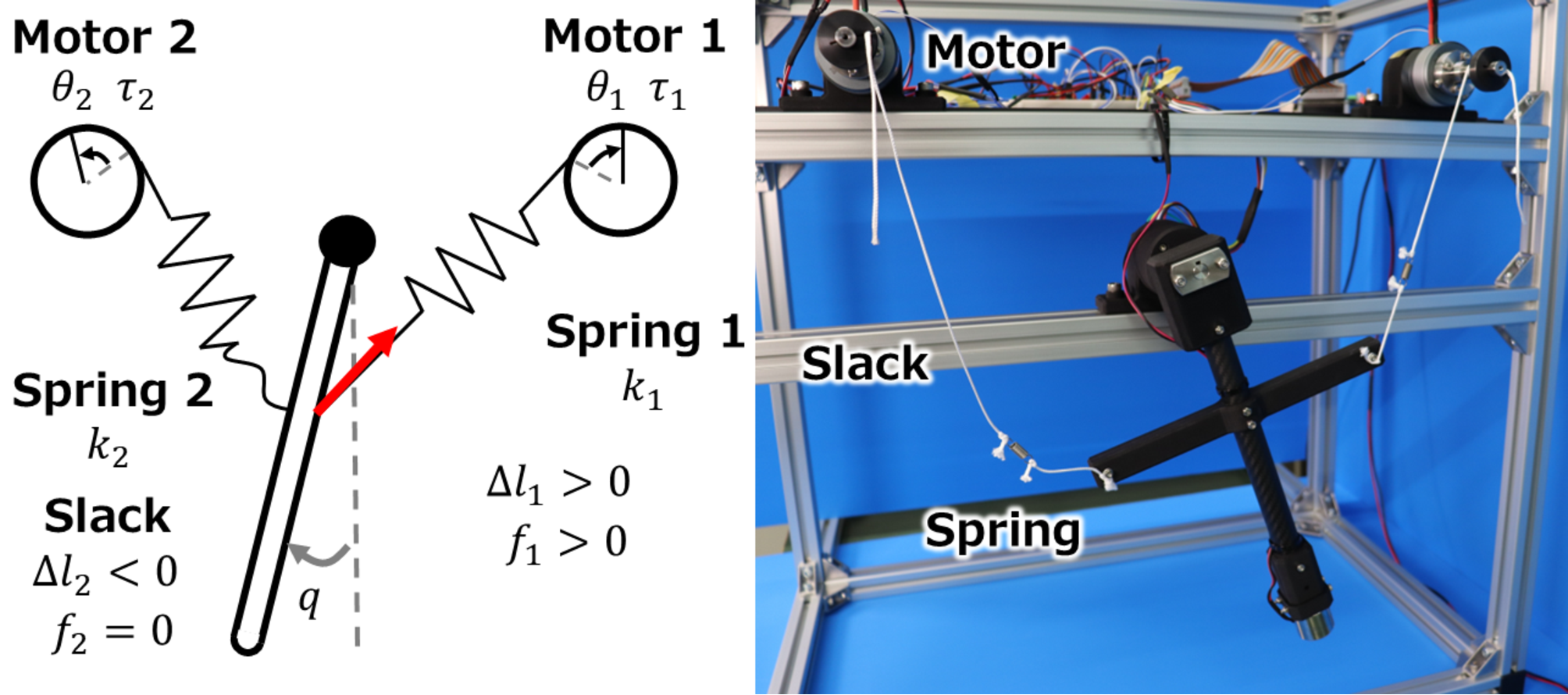}
    \caption{Schematic overview of slack-enabled antagonistic arm.
    When muscle displacement is negative ($\Delta l_i<0$), tension $f_i$ becomes zero.
    Hence, antagonistic muscle does not hinder agonistic muscle.
    This phenomenon is also observed in real robot. }
    \label{fig:slack_enabled_antagonisitc_arm}
\end{figure}

\section{DiffSAM: Differentiable Simulation with Slack-Enabled Artificial Muscles}
\label{sec:model}
Musculoskeletal robots have been developed utilizing artificial muscles \cite{asano2017design,hosoda2012anthropomorphic}. 
Although various artificial muscles have been proposed, such as pneumatic artificial muscles~\cite{tondu2000modeling}, in this study we focus on series elastic artificial muscles~\cite{asano2017design}.
They can be described by a relatively simple motor-and-spring model, which facilitates analytical formulation. 
In addition, compared with artificial muscles whose contraction stroke is inherently limited, series elastic artificial muscles can secure a large contraction stroke through motor winding.

However, these muscles exhibit a non-differentiable point in tension due to muscle slack, which hinders gradient-based optimization. 
To handle this problem, we build on differentiable simulation, which provides gradient information for optimization~\cite{newbury2024review}, and extend it to series elastic systems. 
In the following, we describe this extended simulator, called ``DiffSAM''. 

\subsection{Musculoskeletal Structure}
One of the important properties of series elastic artificial muscles is their ability to exploit elastic energy for explosive tasks. 
With appropriate spring settings and motor control, the muscle stores elastic energy and releases it instantaneously as kinetic energy. 
By using the muscles, we simulate a 1-DoF antagonistic arm, a basic module of a musculoskeletal robot (Fig.~\ref{fig:slack_enabled_antagonisitc_arm}). 
A rigid link is driven by two series elastic artificial muscles arranged antagonistically and rotates about a fixed joint by the joint angle $q$. 
Each muscle (muscle~$i$, $i=1,2$) consists of a motor (motor~$i$) and a linear spring (spring~$i$) connected in series, and exerts a unilateral tension $f_i$ on the link through a tendon.

% Since throwing requires exploiting elastic energy at the ball-releasing moment, this paper focuses on a throwing task as a representative explosive task. 

% The throwing task is performed by a 1-DoF link driven by two series elastic artificial muscles arranged antagonistically (Fig.~\ref{fig:antagonisitc_arm_discription}). 
% A rigid link, with a ball attached at its tip, rotates about a fixed joint by the joint angle $q$, and gravity acceleration $g$ acts in the negative $Z$-direction.
% Each muscle consists (Muscle~$i$, $i=1,2$) of a motor (Motor~$i$) and a linear spring (Spring~$i$, stiffness $k_i$) connected in series, and exerts a unilateral tension $f_i$ on the link through a tendon. 
% The geometry of each muscle is parameterized by three quantities. 
% The origin coordinate $x_{o,i}$ denotes the horizontal position of Motor~$i$ measured from the joint axis. 
% The insertion coordinate $x_{p,i}$ denotes the horizontal position of the tendon attachment point along the link. 
% The offset $z_p$ denotes the perpendicular distance from the joint axis to the insertion point.  

\subsection{Differentiable Series Elastic Artificial Muscles}
The EoM of the motor $i\ (i=1,2)$ is given by: 
\begin{equation}
  M_i \ddot{\theta}_i + D_i \dot{\theta}_i = \tau_i - r_i f_i ,
  \label{eq:sea_eom}
\end{equation}
where $\theta_i$ is the motor angle, $M_i$ is the inertia, $D_i$ is the damping coefficient, $\tau_i$ is the motor torque, and $r_i$ is the radius of the pulley. 
When the antagonistic muscle is allowed to slack, the tension of the agonistic muscle is not hindered, enabling powerful motion of the link (Fig.~\ref{fig:slack_enabled_antagonisitc_arm}). 
In fact, muscle slack is observed in the human musculoskeletal structure~\cite{heroux2020history}. 
% Prior work has shown that the low stiffness of the antagonist in the low-strain regime reduces its resistance to the agonist, thereby enhancing antagonistic actuation performance~\cite{tsai2026hierarchical}.
Therefore, we introduce a slack-enabled tension model that eliminates the resistance from the antagonistic muscle. 
However, the muscle slack makes the EoM non-smooth at zero spring displacement, so that the gradient is undefined at the slack transition. 
To address this issue, we formulate the tension $f_i$ using softplus approximation:  
\begin{align}
  f_i 
  % &= k_i\,\mathrm{softplus}(\Delta l_i) \notag \\
      &= k_i\,\beta \log\!\left(1 + \exp\frac{\Delta l_i}{\beta}\right),
  \label{eq:tension}
\end{align}
where $k_i$ is the spring constant of the linear spring $i$, 
$\beta>0$ is a smoothing parameter,
$\Delta l_i$ is the displacement of the spring given by
\begin{equation}
  \Delta l_i = l_i(q) + r_i \theta_i - l_{i,0}.
  \label{eq:elongation}
\end{equation}
$l_i(q)$ is the distance between motor~$i$ and the link, determined by the joint angle~$q$, and $l_{i,0}$ is the natural length of the tendon. 
% If the slack is modeled naively (e.g., $f_i=0$ for $\Delta l_i<0$ and $k_i\Delta l_i$ otherwise), tension is non-differentiable at $\Delta l_i=0$.
% On the other hand, modeling tension as in Eq.~\eqref{eq:tension} makes it smooth at $\Delta l_i=0$. 
% The unilateral tension law \(f_i=k_i\max(0,\Delta l_i)\)~\cite{lens2012dynamic} is non-differentiable at \(\Delta l_i=0\), whereas Eq.~\eqref{eq:tension} provides a smooth approximation of this law.

% Tendon slackening has been modeled by the unilateral tension law \(f_i=k_i\max(0,\Delta l_i)\)~\cite{lens2012dynamic}, which is non-differentiable at \(\Delta l_i=0\). 
% Eq.~\eqref{eq:tension} provides a smooth approximation of this law. 
Muscle slack has been modeled by the unilateral tension law $f_i = k_i \max(0, \Delta l_i)$~\cite{lens2012dynamic}. 
This law is not only non-differentiable at $\Delta l_i = 0$ but also yields a zero gradient of the tension for $\Delta l_i < 0$. 
Eq.~\eqref{eq:tension} is a softplus approximation of this law, which not only smooths the non-differentiable point at $\Delta l_i = 0$ but also retains a small but non-zero gradient for $\Delta l_i < 0$. 
Consequently, gradient-based optimization does not stall even when slack transitions occur, allowing the solution to be explored in the direction of slackening the muscle.

% \begin{figure}[t]
%     \centering
%     \includegraphics[width=0.7\columnwidth]{figs/softplus.eps}
%     \caption{Tension term using softplus function and maximum function. 
%     Softplus function is continuous while maximum function introduces non-differentiable point at $\Delta l_i=0$. }
%     \label{fig:soft_plus}
% \end{figure}

Based on this tension model, the stiffness of muscle $i$ is given by
\begin{align}
  \frac{\partial f_i}{\partial \Delta l_i} 
  % &= k_i\,\mathrm{sigmoid}\left(\frac{\Delta l_i}{\beta}\right) \\
                                           &= \frac{k_i}{1+\exp \left( -\frac{\Delta l_i}{\beta} \right)}. 
  \label{eq:stiffness}
\end{align}
Let $\bm K_m = \mathrm{diag}(\frac{\partial f_1}{\partial \Delta l_1},\frac{\partial f_2}{\partial \Delta l_2})$ be the muscle stiffness matrix.  
The joint stiffness $K_j$ is given by: 
\begin{align}
  K_j = \bm G^T \bm K_m \bm G,
  \label{eq:joint_stiffness}
\end{align}
where $\bm G = -\frac{\partial \Delta \bm l}{\partial q}= -\frac{\partial \bm l}{\partial q}$ is the muscle Jacobian, 
$\Delta\bm l= \begin{bmatrix}
    \Delta l_1 & \Delta l_2
\end{bmatrix}^{T}$ is the displacement vector, and
$\bm l= \begin{bmatrix}
    l_1 & l_2
\end{bmatrix}^{T}$ is the distance vector. 
Following the formulation of joint stiffness in~\cite{mcintyre1996stable}, Eq.~\eqref{eq:joint_stiffness} omits the term
$(\partial\bm{G}^T/\partial q)\bm{f}$, which accounts for the dependence of the moment arms. 
Therefore, $K_j$ represents the joint stiffness contributed by the muscle stiffness. 

To trace the energy flow, we evaluate the mechanical power transmitted through the tendons. Since the muscles act on the link only through the tension, the muscle power $P_j$ transmitted to the link is given by:
\begin{align}
  P_j = \dot q \tau_j = \dot q \bm G^T \bm f,
  \label{eq:power}
\end{align}
where $\tau_j$ is the joint torque and 
$\bm f= \begin{bmatrix}
    f_1 & f_2
\end{bmatrix}^{T}$ is the tension vector. 
Note that $P_j$ represents the energy flow between the elastic energy stored in the springs and the kinetic energy of the link. 
Its sign indicates the direction of this flow: $P_j < 0$ while the link does work on the springs and elastic energy is stored, and $P_j > 0$ while the stored energy is released and converted into the kinetic energy of the link.

To implement the model of the series elastic artificial muscle, we use MuJoCo XLA (MJX)~\cite{deepmind2026mujoco_mjx}. 
MJX is an expansion of MuJoCo~\cite{todorov2012mujoco} based on the automatic differentiation framework JAX~\cite{jax2018github}. 
The tendon module in MJX simulates the tension acting on the link. 
At each time step, we evaluate $f_i$ from Eq.~\eqref{eq:tension} and pass it to the tendon module, while the EoM \eqref{eq:sea_eom} is integrated using the semi-implicit Euler method.
% Note that the tension model \eqref{eq:tension} facilitates stable gradient propagation by smoothing the non-differentiable point at $\Delta l_i = 0$. 

% ===== Section 3 =====
\section{Motor Control with Radial Basis Functions}
% In this section, we describe the motor control of the series elastic artificial muscle. 
% To fully exploit the performance of a series elastic actuator, it is essential to store energy in the spring up to the allowable constraint limit. 
% Therefore, in previous works, the motor torque trajectory is discretized over time and optimized to satisfy the constraint on motor performance and range of motion. 
% Following these approaches, we formulate the motor torque trajectory $\tau_i$ in a discretized form.

% When the high-dimensional motor control is optimized (e.g., motor torque trajectory), gradient based method method is used. 
% Most famous approach is optimal control~\cite{betts2010practical}. 
% For the co-design of elastic actuators, gradient based methods are utilized in the control optimization stage~\cite{nieto2019minimizing,vivas2023minimizing}. 
% Following these approaches, we optimize the motor torque trajectory $\tau_i$ with a gradient-based method.

The time horizon $T$ is discretized into $N$ steps with time step $\Delta t$. 
Then, $\tau_{i,n}$ denotes the torque $\tau_{i}$ at the $n$-th step ($n=0,\ldots, N-1$).  
To represent the control input over the entire horizon, we formulate it in matrix form: 
$ 
\bm U = 
    \begin{bmatrix} 
        \bm u_0 & 
        \bm u_1 & 
        \cdots & 
        \bm u_{N-1} 
    \end{bmatrix}^{T}, 
\label{eq:control} 
$ 
where 
$\bm u_n = 
\begin{bmatrix} 
\tau_{1,n}  & \tau_{2,n}
\end{bmatrix}^{T}$ 
is the control input vector at the $n$-th step. 

When a high-dimensional torque trajectory is optimized using a gradient-based optimizer without regularizing high acceleration, the optimal solution may result in a jerky trajectory~\cite{nieto2019minimizing}. 
To address this issue, we represent $\bm U$ with Radial Basis Functions (RBFs): 
\begin{equation}
  \bm U = \bm \Phi \bm W,
  \label{eq:rbf_1}
\end{equation}
where $\bm W \in \mathbb R^{M\times2} $ is the weight matrix and $\bm \Phi \in \mathbb R^{N\times M}$ is the matrix of RBFs. 
The $(n,m)$-th element of $\bm \Phi$ is given by:
\begin{equation}
  \bm \Phi_{n,m}=\frac{\phi_{n,m}}{\sum_{l=1}^M \phi_{n,l}},
  \label{eq:rbf_2}
\end{equation}
\begin{equation}
  \phi_{n,m}=\exp \big(-\frac{(t_n-c_m)^2}{2\sigma^2}\big),
  \label{eq:rbf_3}
\end{equation}
where $t_n$ is the time at the $n$-th step, and $c_m$ and $\sigma$ are the center and width of the RBF, respectively. 
$c_m$ is uniformly distributed over $[0,T]$.
% i.e., $c_m=\frac{m-1}{M-1}T$, for $m=1,\ldots,M$.
Note that when $M$ is chosen to be less than $N$, $\bm U$ represents smooth trajectories.

% ===== Section 4 =====
\section{Co-design of Body Structure and Motor Control}
\subsection{Problem Formulation}
In this section, we describe how to optimize the body structure and the motor control simultaneously --- a process we refer to as ``co-design''. 
% The co-design is decomposed into a bilevel-optimization consisting of a upper-level problem that optimizes the body structure and a lower-level problem that optimizes the motor control. 
Let $\bm \xi$ be the parameter vector of the body structure.
Then, both $\bm W$ and $\bm \xi$ are optimized by solving the optimization problem: 
\begin{equation}
    \begin{aligned}
    \min_{\bm{W},\,\bm{\xi}}\quad
    & J(\bm{W},\,\bm{\xi}) \\
    % & J(\bm{W},\,\bm{\xi}) = -\alpha\, d(q_N, \dot{q}_N) \\
    % \text{s.t.}\quad
    \text{s.t.}\quad & |\tau_{i,n}| \leq \tau_{\max} \\
    & |\dot{\theta}_{i,n}| \leq \dot{\theta}_{\max} \\
    & \Delta l_{\min} \leq \Delta l_{i,n} \leq \Delta l_{\max} \\
    & |q_{n}| \leq q_{\max} \\
    & \bm \xi_{\min} \leq \bm \xi \leq \bm \xi_{\max},
    \end{aligned}
    \label{eq:co_design}
\end{equation}
% where $d(q_N, \dot{q}_N)$ is the throwing distance determined by the joint angle and angular velocity at $n=N$ following~\cite{braun2012exploiting}. 
where $J(\bm{W},\,\bm{\xi})$ is the cost function.   
$\dot{\theta}_{i,n}$, $\Delta l_{i,n}$, and $q_n$ are the angular velocity of motor $i$, the displacement of spring $i$, and the joint angle at time step $n$. 
$\tau_{\max}$, $\dot{\theta}_{\max}$, and $q_{\max}$ are the bounds of the torque, the angular velocity, and the joint angle. 
$\Delta l_{\max}$ and $\Delta l_{\min}$ are the upper and lower bounds of the displacement. 
$\bm \xi_{\min}$ and $\bm \xi_{\max}$ are the lower and upper bounds of the body structure.

Note that to store elastic energy, the motor should inject energy as much as the power constraint allows. 
Hence, the torque and angular velocity constraints are added to represent the power limit. 
In addition, $\Delta l_{\max}>0$ is set to represent the limitation of spring elongation, and $\Delta l_{\min}\leq0$ is also set to represent muscle slack.

To solve the optimization problem~\eqref{eq:co_design}, we use Adam, an efficient gradient-based optimizer \cite{kingma2015adam}. 
Since Adam cannot directly handle constraint functions, we use a penalty method to replace Eq.~\eqref{eq:co_design} with an unconstrained optimization problem. 
The optimization problem~\eqref{eq:co_design} can be rewritten as: 
\begin{equation}
    \begin{aligned}
    \min_{\bm W, \bm \xi}\quad & J(\bm W,\bm \xi) \\
    \text{s.t.}\quad & g_c(\bm W, \bm \xi)\leq 0,
    \end{aligned}
    \label{eq:constraint_optimization}
\end{equation}
where $g_c(\bm W, \bm \xi)$ is the $c$-th inequality constraint, which holds for all $c = 1,\ldots,C$, and $C$ is the number of inequality constraints. 
Then, the penalized objective function $\bar J(\bm W, \bm \xi)$ is given by: 
\begin{equation}
    \begin{aligned}
    \bar J(\bm W, \bm \xi)
    =
    &J(\bm W, \bm \xi) +\sum_{c=1}^{C}\frac{\rho_c}{2}\,\max\bigl(0,g_c(\bm W, \bm \xi)\bigr)^2, 
    \end{aligned}
\end{equation}
where $\rho_c$ is the penalty coefficient for the $c$-th constraint. 

To calculate the gradient, we use DiffSAM, an extended differentiable simulator as mentioned in Section II. 
The differentiable simulator is programmed using automatic differentiation~\cite{baydin2018automatic}. 
The automatic differentiation expands a computational graph according to the chain rule and computes the gradient by traversing the local gradients of each operation on the graph. 
In our case, $\nabla_{\bm W} \bar J$ and $\nabla_{\bm \xi} \bar J$ are calculated by traversing the local gradients in reverse mode. 

\begin{algorithm}[t]
\caption{Alternating optimization for co-design}
\label{alg:bilevel}
\begin{algorithmic}[1]
\Require
    \Statex \quad $\bm{\xi}_0$: Initial values of the body structure
    \Statex \quad $\bm{W}_0$: Initial values of the RBF weight matrix
    \Statex \quad $N_0$: Number of initialization updates
    \Statex \quad $N_{\mathrm{w}}$: Number of lower-level updates
    \Statex \quad $N_a$: Total number of iterations
\Ensure
    \Statex \quad $\bm{W}^\star$: Optimized RBF weight matrix
    \Statex \quad $\bm{\xi}$: Optimized body structure
    
\State $\bm{\xi} \leftarrow \bm{\xi}_0$, $\bm{W} \leftarrow \bm{W}_0$, $\bar{J}^{\bm{W}} \leftarrow +\infty$
\State $\bar J(\bm{W},\bm{\xi}), \nabla_{\bm{W}}\bar J\gets\mathrm{DiffSAM}(\bm{W}, \bm \xi)$

\Comment{Initialize motor control}
\For{$n = 1, 2, \ldots, N_0$}
    \State $\bm{W} \leftarrow \mathrm{Adam}(\bm{W},\, \nabla_{\bm{W}} \bar{J})$
    \State $\bar J(\bm{W}, \bm{\xi}), \nabla_{\bm{W}}\bar J\gets\mathrm{DiffSAM}(\bm{W}, \bm \xi)$
    \If{$\bar{J}(\bm{W}, \bm{\xi}) < \bar{J}^{\bm{W}}$} 
        \State $\bar{J}^{\bm{W}} \leftarrow \bar{J}(\bm{W}, \bm{\xi})$, \ \ $\bm{W}^{\star} \leftarrow \bm{W}$
    \EndIf
\EndFor

\Comment{Alternating optimization}
\While{$n < N_{a}$}

    \Comment{Body structure optimization}
    \State $\bar J(\bm{W}^{\star}, \bm{\xi}),\ \nabla_{\bm{\xi}} \bar J \gets \mathrm{DiffSAM}( \bm{W}^{\star},\bm{\xi})$
    \State $\bm{\xi} \leftarrow \mathrm{Adam}(\bm{\xi},\, \nabla_{\bm{\xi}} \bar{J})$

    \Comment{Motor control optimization}
    \State $\bar J( \bm{W}^{\star}, \bm{\xi}), \nabla_{\bm{W}}\bar J\gets\mathrm{DiffSAM}( \bm{W}^{\star}, \bm \xi)$
    \State $\bar{J}^{\bm{W}} \leftarrow \bar{J}( \bm{W}^\star, \bm{\xi})$, \ \ $\bm{W} \leftarrow \bm{W}^\star$
    \For{$m = 1, 2, \ldots, N_{\mathrm{w}}$}
        \State $\bm{W} \leftarrow \mathrm{Adam}(\bm{W},\, \nabla_{\bm{W}} \bar{J})$, \ \ $n \leftarrow n + 1$
        \State $\bar J(\bm{W}, \bm{\xi}), \nabla_{\bm{W}}\bar J\gets\mathrm{DiffSAM}(\bm{W},\bm \xi)$
        \If{$\bar{J}(\bm{W}, \bm{\xi}) < \bar{J}^{\bm{W}}$}
            \State $\bar{J}^{\bm{W}} \leftarrow \bar{J}(\bm{W}, \bm{\xi})$, \ \ $\bm{W}^{\star} \leftarrow \bm{W}$
        \EndIf
        \State \textbf{if} $n \ge N_{a}$ \textbf{then break}
    \EndFor
\EndWhile
\State \Return $\bm{W^{\star}}$, $\bm{\xi}$
\end{algorithmic}
\end{algorithm}

\subsection{Alternating Optimization}
To solve Eq.~\eqref{eq:co_design}, we decompose it into a bilevel optimization problem consisting of an upper-level problem for the body structure and a lower-level problem for the motor control.
In the following, we describe how to solve this problem. 
At first, the weight matrix of the RBFs $\bm W$ is initialized. 
In the initialization, Adam updates $\bm W$ for $N_{0}$ iterations according to the gradient $\nabla_{\bm W} \bar J$. 
Then, the body structure and the motor control are optimized alternately. 
In body structure optimization, Adam updates $\bm \xi$ once according to the gradient $\nabla_{\bm \xi} \bar J$.
In motor control optimization, Adam updates $\bm W$ for $N_{\text{w}}$ iterations according to the gradient $\nabla_{\bm W} \bar J$. 
These optimizations are repeated until the total number of iterations reaches $N_a$. 
The specific algorithm is presented in Algorithm~\ref{alg:bilevel}. 

It is important to point out that the gradient-based optimization performs a local search. 
Moreover, since $\bm W$ is a high-dimensional matrix, applying multiple initializations to $\bm W$ requires searching over a large number of initial points. 
To mitigate the effect of local minima, we apply multiple initializations only to $\bm \xi$ to select the best possible solution of the body structure.

% ===== Section 5 =====
\begin{figure}[t]
    \centering
    \includegraphics[width=0.9\columnwidth]{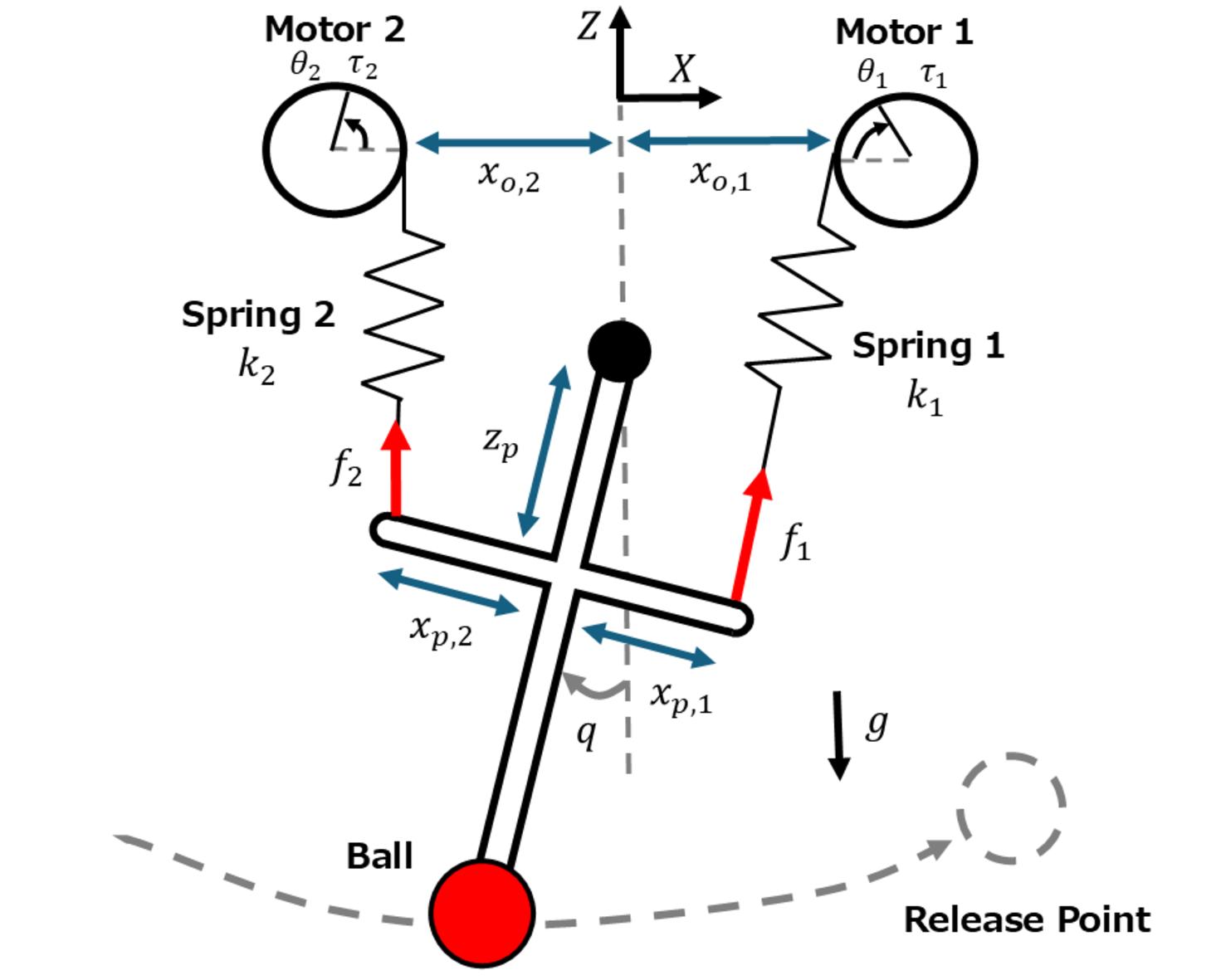}
    \caption{Musculoskeletal model for ball throwing task. 
    1-DoF link is driven by two series elastic artificial muscles. 
    Ball is attached to tip of link and thrown by releasing attachment.}
    \label{fig:antagonisitc_arm_discription}
\end{figure}

\begin{table}[t]
  \centering
  \caption{Simulation parameters}
  \label{tab:motor_params}
  \begin{tabular}{@{}ll@{}}
    \toprule
    Parameter & Value \\
    \midrule
    Link length               & $0.30\ \mathrm{[m]}$  \\
    Link mass                 & $0.25\ \mathrm{[kg]}$ \\
    Ball radius               & $0.02\ \mathrm{[m]}$  \\
    Ball mass                 & $0.01\ \mathrm{[kg]}$ \\
    Ground height                 & $-0.6\ \mathrm{[m]}$ \\
    $M_i$ & $7.945\times10^{-6}\ \mathrm{[kgm^2]}$ \\
    $D_i$ & $3.88\times10^{-3}\ \mathrm{[Nms/rad]}$ \\
    $r_i$          & $1.0\times10^{-2}\ \mathrm{[m]}$ \\
    $\beta$         & $1.0\times10^{-3}\ \mathrm{[m]}$ \\
    $g$            & $9.81\ \mathrm{[m/s^2]}$ \\
    $T$                   & $1.0\ \mathrm{[s]}$ \\
    $\Delta t$            & $1.0\times10^{-3}\ \mathrm{[s]}$ \\
    \bottomrule
  \end{tabular}
\end{table}

\begin{table}[t]
  \centering
  \caption{Hyperparameters}
  \label{tab:penalty}
  \begin{tabular}{@{}lll@{}}
    \toprule
    Parameter & Value\\
    \midrule
    $\alpha$                     & $0.1$        \\
    $\rho_{\tau}$                 & $1.0$      \\
    $\rho_{q}$               & $50.0$       \\
    $\rho_{\dot{\theta}}$ & $1.0\times10^{-3}$ \\
    $\rho_{\Delta l}$              & $1.0\times10^{3}$   \\
    $\rho_{k}$           & $10.0$       \\
    $\rho_{x_{o}}$           & $1.0\times10^{4}$   \\
    $\rho_{x_{p}}$              & $1.0\times10^{4}$   \\
    $\rho_{z_{p}}$              & $1.0\times10^{4}$   \\
    % \midrule
    $\tau_{\max}$                       & $0.3\ \mathrm{[Nm]}$ \\
    $q_{\max}$                     & $\pi/2\ \mathrm{[rad]}$ \\
    $\dot{\theta}_{\max}$     & $73.0\ \mathrm{[rad/s]}$ \\
    $\Delta l_{\max}$                    & $0.04\ \mathrm{[m]}$ \\
    $\Delta l_{\min}$ with slack         & $-0.04\ \mathrm{[m]}$ \\
    $\Delta l_{\min}$ without slack      & $0.0\ \mathrm{[m]}$ \\
    $\bm \xi_{\max}$ for case (A)                 & 
    $\left[\begin{array}{@{}*{1}{c@{\ }}c@{}}
    2600 & 0.2
    \end{array}\right]^{T}$ \\
    % $\begin{bmatrix}2600 & 0.2\end{bmatrix}^{T}$  &  \\
    $\bm \xi_{\min}$ for case (A)                 & 
    $\left[\begin{array}{@{}*{1}{c@{\ }}c@{}}
    100 & 0.0
    \end{array}\right]^{T}$ \\
    % $\begin{bmatrix}100.0 & 0.0\end{bmatrix}^{T}$  &  \\
    $\bm \xi_{\max}$ for case (B)                 & 
    $\left[\begin{array}{@{}*{6}{c@{\ }}c@{}}
    2600 & 2600 & 0.15 & -0.05 & 0.15 & -0.05 & 0.2
    \end{array}\right]^{T}$ \\
    $\bm \xi_{\min}$ for case (B)                 & 
    $\left[\begin{array}{@{}*{6}{c@{\ }}c@{}}
    100 & 100 & 0.05 & -0.15 & 0.05 & -0.15 & 0.0
    \end{array}\right]^{T}$ \\
    % \midrule
    % \multicolumn{3}{@{}l}{\textit{Adam (learning rate / gradient clip norm)}}\\
    % RBF weights $W$         & $5\times10^{-3}\ /\ 10^{4}$   & \\
    % z-height $d$            & $2\times10^{-3}\ /\ 0.5$      & \\
    % Spring constant $k$     & $50\ /\ 10^{-4}$             & \\
    % Insertion x $x_{i}$     & $10^{-3}\ /\ 1.0$            & \\
    % Origin x $x_{o}$        & $10^{-3}\ /\ 1.0$            & \\
    \bottomrule
  \end{tabular}
\end{table}

\section{Case Study: Optimal Ball Throwing}
Maximizing the throwing distance of a ball requires high power output at the moment of release, which is achieved by rapidly converting elastic energy into kinetic energy. 
Therefore, this paper focuses on a throwing task as a representative explosive task. 
The throwing task is performed by a 1-DoF link driven by two series elastic artificial muscles arranged antagonistically (Fig.~\ref{fig:antagonisitc_arm_discription}). 
A rigid link rotates about a fixed joint by the joint angle $q$.
A ball attached to the tip of the link is released at $t=T$.
Gravitational acceleration $g$ acts in the negative $Z$-direction.
Each muscle (muscle~$i$, $i=1,2$) consists of a motor (motor~$i$) and a linear spring (spring~$i$, stiffness $k_i$) connected in series, and exerts tension $f_i$ on the link through a tendon. 
The geometry of each muscle is parameterized by three quantities. 
The origin coordinate $x_{o,i}$ denotes the horizontal position of motor~$i$ measured from the joint axis. 
The insertion coordinate $x_{p,i}$ denotes the horizontal position of the tendon attachment point along the link. 
The offset $z_p$ denotes the perpendicular distance from the joint axis to the insertion point.  
For the throwing task, the cost function in Eq.~\eqref{eq:co_design} is specified as 
\begin{equation}
J(\bm{W},\,\bm{\xi}) = -\alpha\, d(q_N, \dot{q}_N),
\label{eq:distance}
\end{equation}
where $d(q_N, \dot{q}_N)$ is the throwing distance determined by the joint angle and angular velocity at $n=N$ following~\cite{braun2012exploiting}, and $\alpha$ is a weight value. 

We validated the effectiveness of our framework by comparing configurations that allow muscle slack against those that do not.
With muscle slack, $\Delta l_{\min}$ in Eq.~\eqref{eq:co_design} is set to negative. 
Since excessive slack would cause the tendon to detach from the pulley in an actual robot, we set $\Delta l_{\min}=-\Delta l_{\max}$, matching the maximum extension length. 
Conversely, without muscle slack, $\Delta l_{\min}$ in Eq.~\eqref{eq:co_design} is set to zero.

% 1.96 1.82

This comparison is conducted for two different cases --- (A) a simple symmetric case, and (B) a complex asymmetric case. 
In case (A), the origin and insertion coordinates are kept constant ($x_{o,1}=-x_{o,2}=0.1\ \mathrm{[m]}$, $x_{p,1}=-x_{p,2}=0.1\ \mathrm{[m]}$), and the symmetric spring constant ($k_1=k_2=k$) and the offset $z_p$ are set to be the design parameters. 
Hence, the parameter vector of the body structure is set to
\begin{equation}
  \bm{\xi} =
  \begin{bmatrix}
    k & z_p
  \end{bmatrix}^{T}.
\end{equation}
The weight matrix of RBFs $\bm W$ is initialized for $N_0=2000$ iterations. 
Then, $\bm \xi$ is once updated every $N_{\mathrm{w}}=100$ updates of $\bm W$. 
This alternation continues until $N_a=13000$. 
% The interest of case (1) is comparing the optimization results against a baseline where the motor control is only optimized while the body structure is held fixed. 

Conversely, in case (B), $k_1$, $k_2$, $x_{o,1}$, $x_{o,2}$, $x_{p,1}$, $x_{p,2}$, and
$z_p$ are set to be design parameters. Hence, the parameter vector of
the body structure is set to
\begin{equation}
  \bm{\xi} =
  \begin{bmatrix}
    k_1 & k_2 & x_{o,1} & x_{o,2} & x_{p,1} & x_{p,2} & z_p
  \end{bmatrix}^{T}.
\end{equation}
$\bm{W}$ is initialized for $N_0=2000$ iterations. Then, $\bm{\xi}$ is once updated every $N_{\mathrm{w}}=100$ updates of $\bm{W}$. 
This alternation continues until $N_a=13000$.
% The interest of case (2) is to test the scalability of our framework and to examine whether an anterior-posterior asymmetric musculoskeletal structure, similar to that of humans, emerges through optimization. 

For each case, we used the following configuration. 
The vertical position of motor $i$ measured from the joint axis is set to $0.1\ \mathrm{[m]}$. 
Other simulation parameters are shown in Table~\ref{tab:motor_params}.
The weight values and the bound values used in the objective $\bar{J}$ are listed in Table~\ref{tab:penalty}.
Note that the motor parameters are based on the commercial gimbal motor (Model: GL40 II KV82.5, CubeMars). 
$\bm W$ and $\bm \xi$ were updated with the Adam optimizer using exponential decay rates $\beta_1 = 0.9$ and $\beta_2 = 0.999$. 
Instead of updating the entire design vector $\bm{\xi}$ with a single
optimizer, we assigned a separate Adam optimizer to each design variable.
In case (A), separate optimizers were assigned to $k$ and $z_p$, as well as to $\bm{W}$.
In case (B), separate optimizers were assigned to
$\bm{k} = [\,k_{1} \;\; k_{2}\,]^{T}$,
$\bm{x}_o = [\,x_{o,1} \;\; x_{o,2}\,]^{T}$, $\bm{x}_p = [\,x_{p,1} \;\; x_{p,2}\,]^{T}$, and $z_p$, as well as to $\bm{W}$.
The learning rate and gradient-clipping threshold were set to
$5.0 \times 10^{-3}$ and $1.0 \times 10^{4}$ for $\bm{W}$,
$2.0 \times 10^{-3}$ and $0.5$ for $z_p$,
$50.0$ and $1.0 \times 10^{-4}$ for $k$ and $\bm{k}$, and
$1.0 \times 10^{-3}$ and $1.0$ for $\bm{x}_o$ and $\bm{x}_p$.
% Gradients were clipped by their global norm before each update. 
The simulation starts with the initial conditions where $q=0$, $\dot q=0$, $\theta_i=0$, $\dot \theta_i=0$, and $\Delta l_i=0$. 
The parameters of the RBFs are set to $M=100$ and $\sigma=1.01 \times 10^{-2}$.   
Initial $\bm W = \bm W_0$ is given by fitting the RBFs to an initial torque sequence. 
% $\bm W_0$ is obtained by solving Eq.~\eqref{eq:rbf_1} using the least squares method with
% $\bm U_0=  
% \begin{bmatrix}
%     -0.01 & \cdots & -0.01 \\
%     0.01 & \cdots & 0.01 
% \end{bmatrix}^{T}$. 

\subsection{Symmetric Case}
\begin{figure}[t]
    \centering
    \begin{subfigure}{0.48\linewidth}
        \centering
        \includegraphics[width=\linewidth]{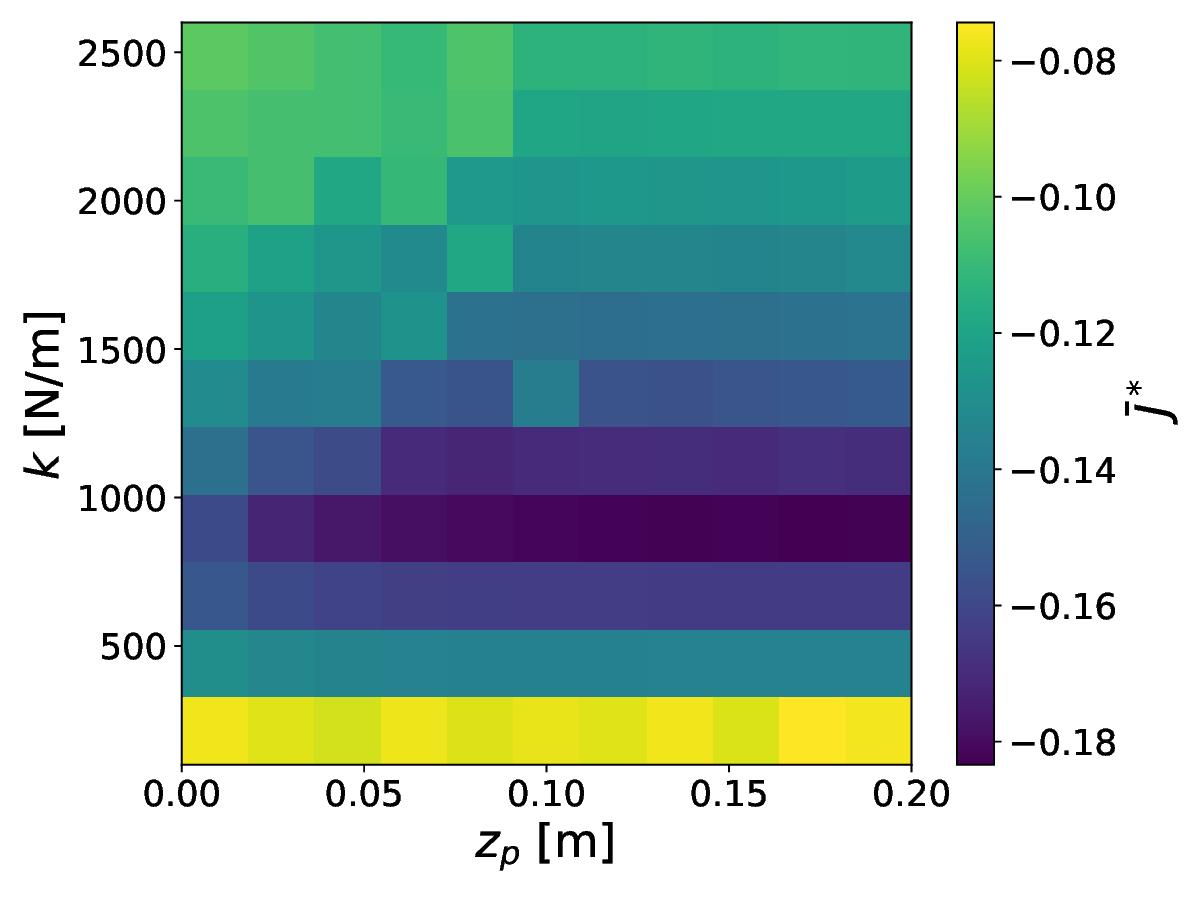}
        \caption{With slack.}
        \label{fig:baseline_with_slack}
    \end{subfigure}
    \hfill
    \begin{subfigure}{0.48\linewidth}
        \centering
        \includegraphics[width=\linewidth]{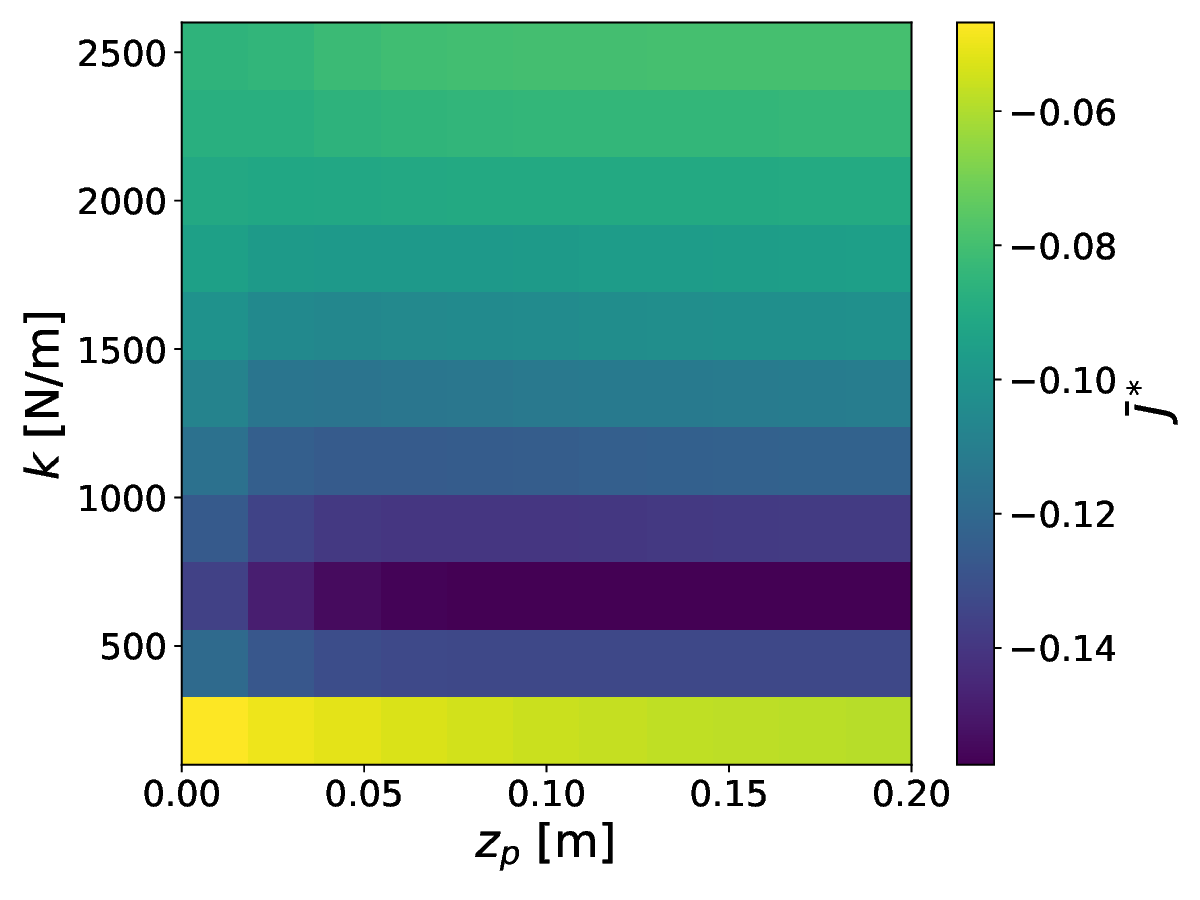}
        \caption{Without slack.}
        \label{fig:baseline_without_slack}
    \end{subfigure}
    \caption{Grid search over design space for (A) symmetric case. 
    Only motor control is optimized for each fixed body structure.}
    \label{fig:baseline}
\end{figure}

The interest of case (A) is to verify that our framework converges to the optimum of the design space. 
Since $\bm\xi$ is two-dimensional in this case, the optimum can be identified in advance by a grid search over $(k, z_p)$.
First, Fig.~\ref{fig:baseline} shows the grid search results in which only the motor control is optimized for each $k$ and $z_p$. 
$k$ and $z_p$ were sampled at 11 equally spaced points over their ranges. 
With muscle slack, the penalized objective function $\bar{J}$ attains its minimum $\bar{J}=-0.183$ at $k=8.50 \times 10^2\ \mathrm{[N/m]}$ and $z_p=0.180\ \mathrm{[m]}$. 
Without muscle slack, the penalized objective function $\bar{J}$ attains its minimum $\bar{J}=-0.157$ at $k=6.00 \times 10^2\ \mathrm{[N/m]}$ and $z_p=0.120\ \mathrm{[m]}$. 
From the grid search results, muscle slack improved the penalized value while both conditions yielded a convex-like landscape with a single minimum over the $(k, z_p)$ design space. Around the minimum, however, the landscape is much shallower along $z_p$ than along $k$.

\begin{figure}[t]
    \centering
    \begin{subfigure}{0.48\linewidth}
        \centering
        \includegraphics[width=\linewidth]{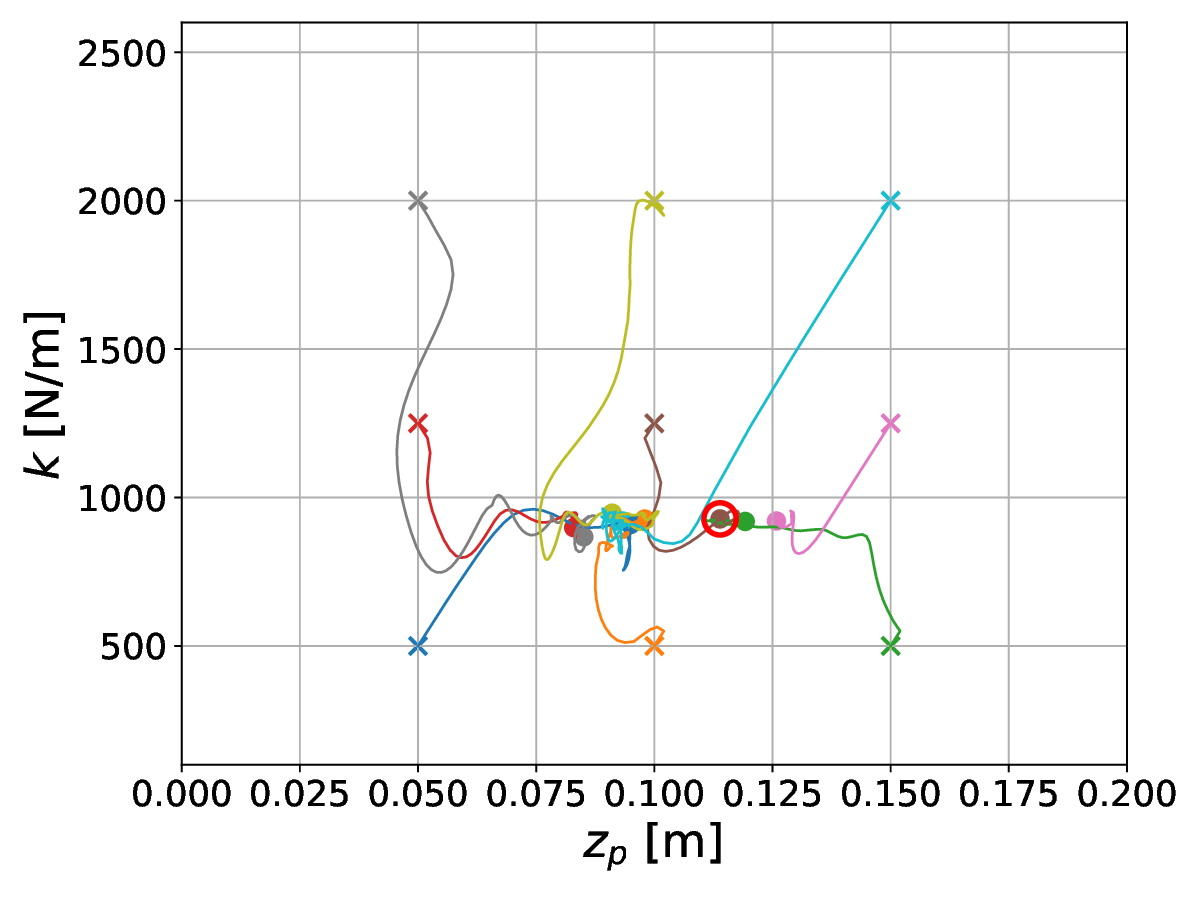}
        \caption{With slack.}
        \label{fig:A_multi_with_slack}
    \end{subfigure}
    \begin{subfigure}{0.48\linewidth}
        \centering
        \includegraphics[width=\linewidth]{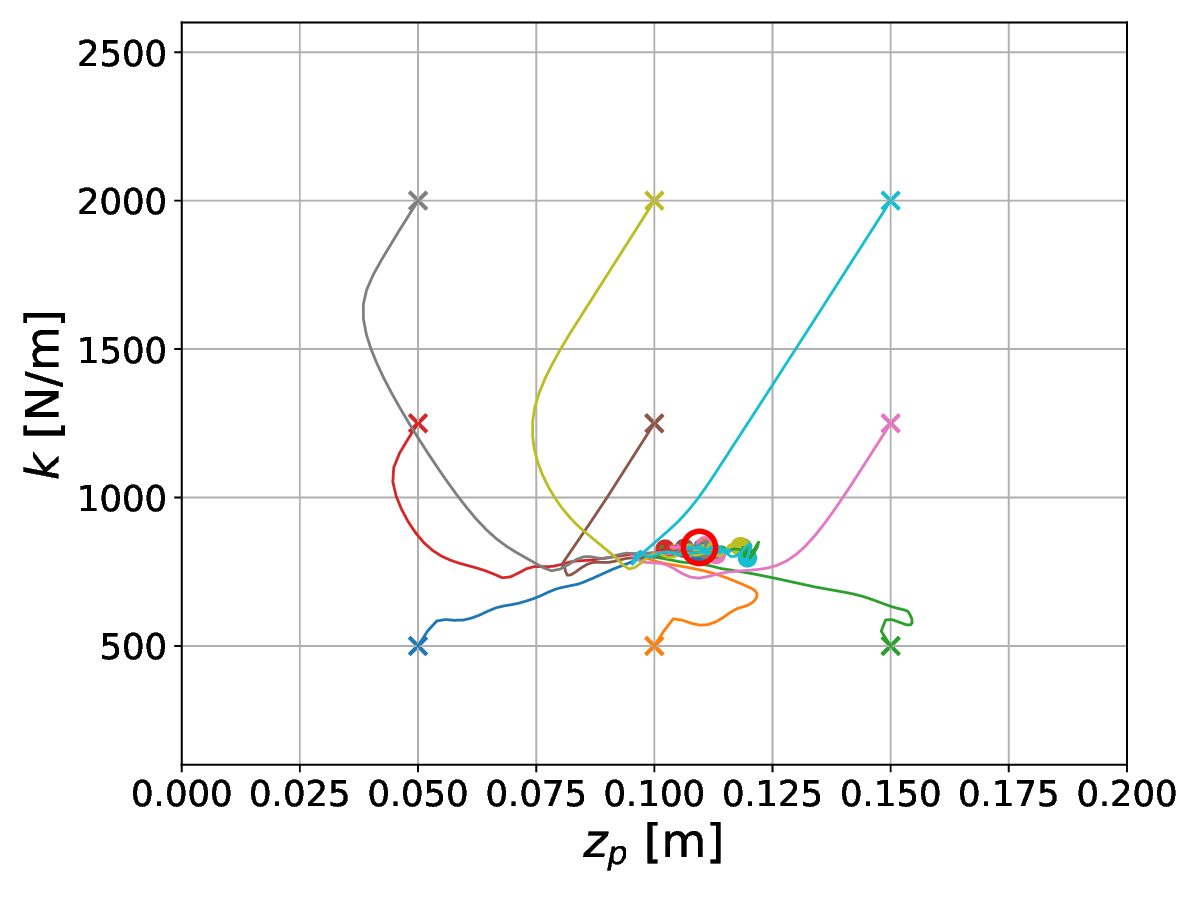}
        \caption{Without slack.}
        \label{fig:A_multi_without_slack}
    \end{subfigure}
    \caption{Co-design results for (A) symmetric case obtained with multiple initializations of body structure (a) with and (b) without muscle slack. 
    Red circle shows optimized result.}
    \label{fig:A_multi_start}
\end{figure}

\begin{figure}[t]
    \centering
    \includegraphics[width=0.65\columnwidth]{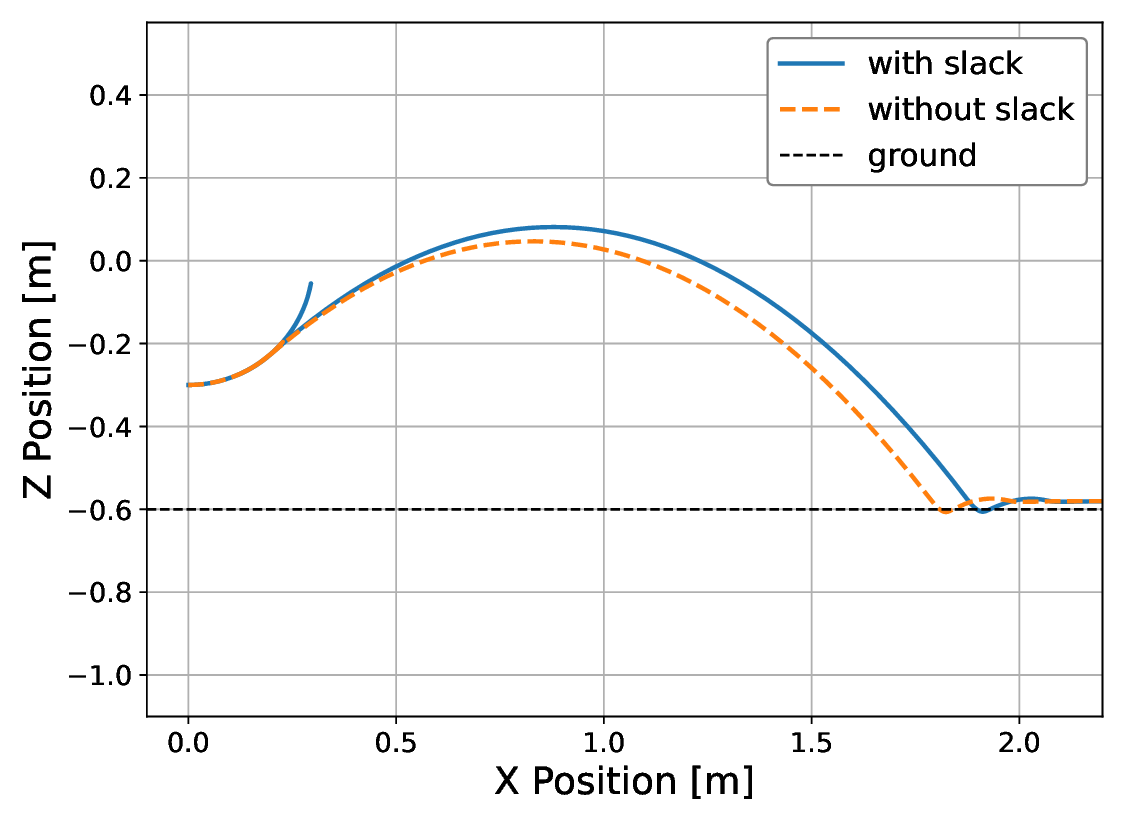}
    \caption{Ball trajectories of optimized solutions for (A) symmetric case with and without muscle slack.
    Black dashed line shows ground height.
    Early part of each trajectory shows ball motion during preparatory back-and-forth movement.}
    \label{fig:A_ball}
\end{figure}

\begin{figure}[t]
    \centering
    \begin{subfigure}{0.48\linewidth}
        \centering
        \includegraphics[width=\linewidth]{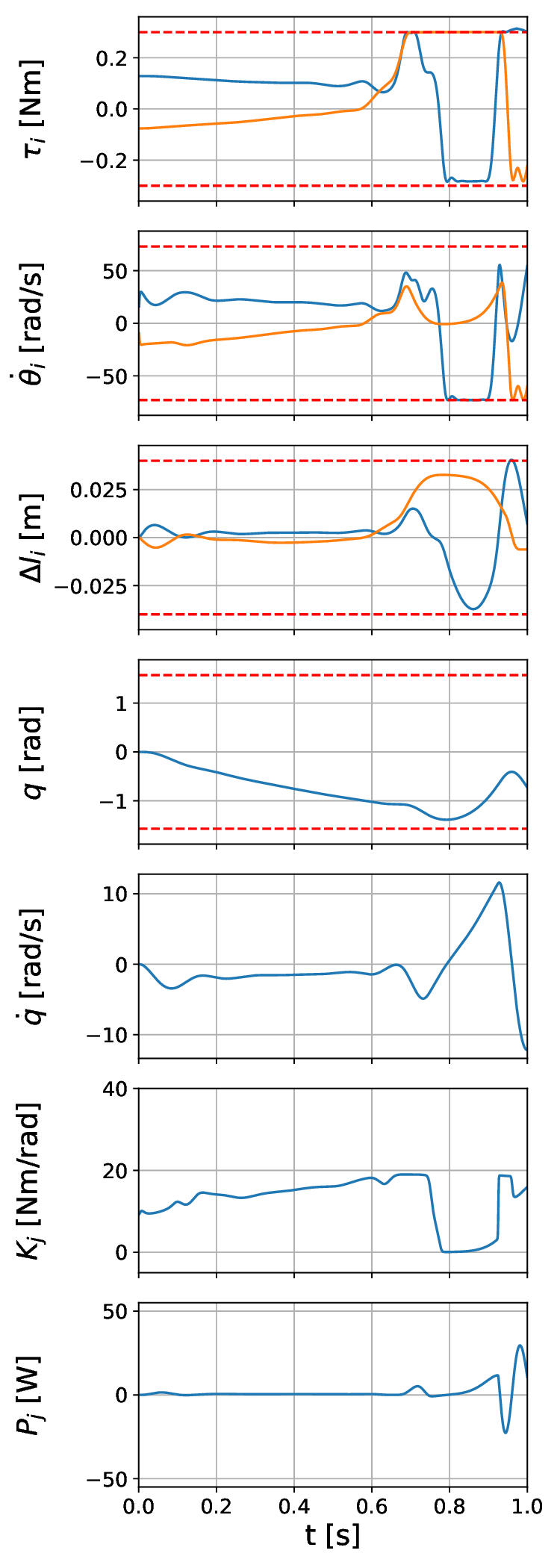}
        \caption{With slack.}
        \label{fig:A_time_series_with_slack}
    \end{subfigure}
    \begin{subfigure}{0.48\linewidth}
        \centering
        \includegraphics[width=\linewidth]{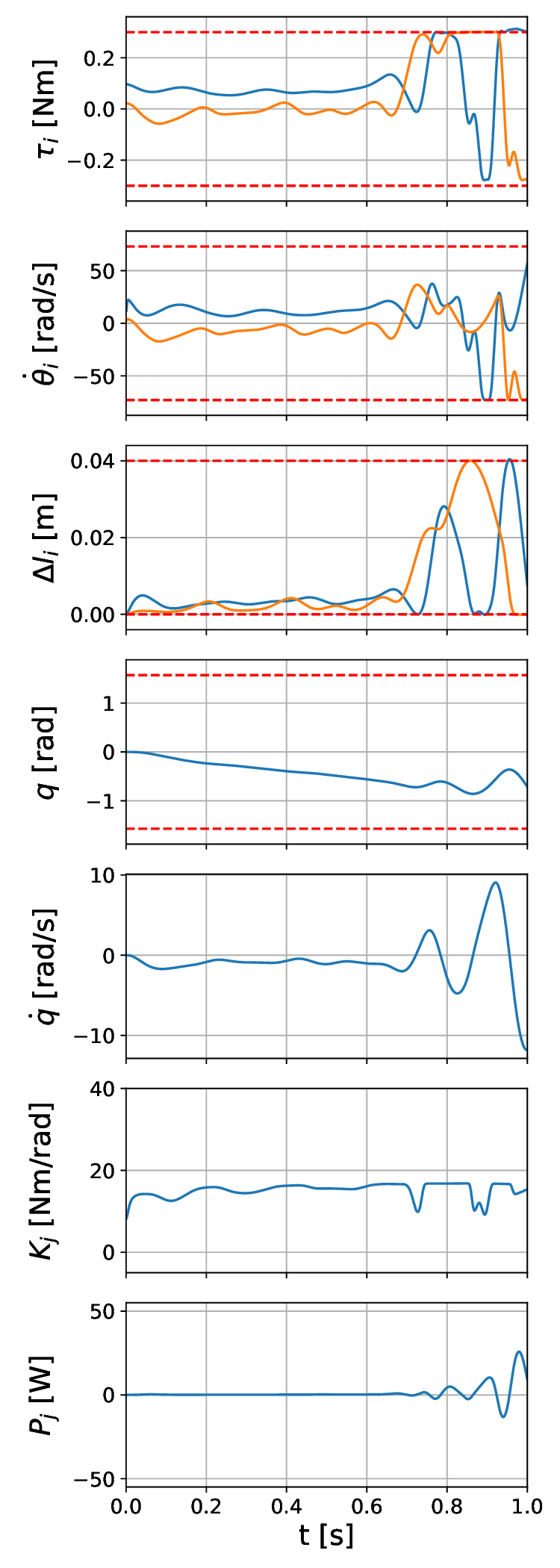}
        \caption{Without slack.}
        \label{fig:A_time_series_without_slack}
    \end{subfigure}
    \caption{Time-series data of optimized solutions for (A) symmetric case, (a) with and (b) without muscle slack.
    Dashed lines indicate corresponding constraint bounds. 
    In plot of $\tau_i$, $\dot \theta_i$, and $\Delta l_i$, blue and orange lines show muscle 1 and 2. }
    \label{fig:A_time_series}
\end{figure}

Building on this observation, the motor control and the body structure were optimized with our framework. 
Fig.~\ref{fig:A_multi_start} shows the results of the co-design with multiple initializations of $\bm \xi$.
In both cases with and without muscle slack, the optimized $\bm \xi$ is located near the reference optimum identified by the grid search. 
With muscle slack, the penalized objective function $\bar{J}$ reaches its minimum $\bar{J}=-0.186$ at $k=9.28 \times 10^2 \ \mathrm{[N/m]}$ and $z_p=0.113\ \mathrm{[m]}$. 
Without muscle slack, the penalized objective function $\bar{J}$ reaches its minimum $\bar{J}=-0.177$ at $k=8.31 \times 10^2\ \mathrm{[N/m]}$ and $z_p=0.110\ \mathrm{[m]}$. 
Fig.~\ref{fig:A_ball} shows the ball trajectories of the optimized solutions with and without muscle slack. 
From these trajectories, the throwing distance with muscle slack ($d=1.88\ \mathrm{[m]}$) was longer than that without muscle slack ($d=1.79\ \mathrm{[m]}$). 
This result shows that allowing muscle slack improved the throwing distance by $5.0\%$. 
Fig.~\ref{fig:A_time_series} shows the time-series data of $\tau_i$, $\dot \theta_i$,  $\Delta l_i$, $q$, $\dot q$, $K_j$, and $P_j$ with and without muscle slack. 
$\tau_i$, $\dot \theta_i$, $q$, and $\Delta l_i$ almost satisfied their inequality conditions. 
% although $\tau_i$, $\dot \theta_i$, and $\Delta l_i$ slightly violated the bounds just before ball release. 
Moreover, with muscle slack, $K_j$ decreased substantially when muscle 1 went slack and then increased markedly. 
Consequently, the elastic energy was stored and then released as kinetic energy, which was reflected in the shift of $P_j$ from negative to positive. 
It should be noted that $K_j$ with muscle slack exhibited larger stiffness modulation than that without muscle slack. 
The peak power with muscle slack ($P_j=29.6\ \mathrm{[W]}$) is higher than that without muscle slack ($P_j=25.8\ \mathrm{[W]}$).  

\subsection{Asymmetric Case}
\begin{figure}[t]
    \centering
    \begin{subfigure}{0.48\linewidth}
        \centering
        \includegraphics[width=\linewidth]{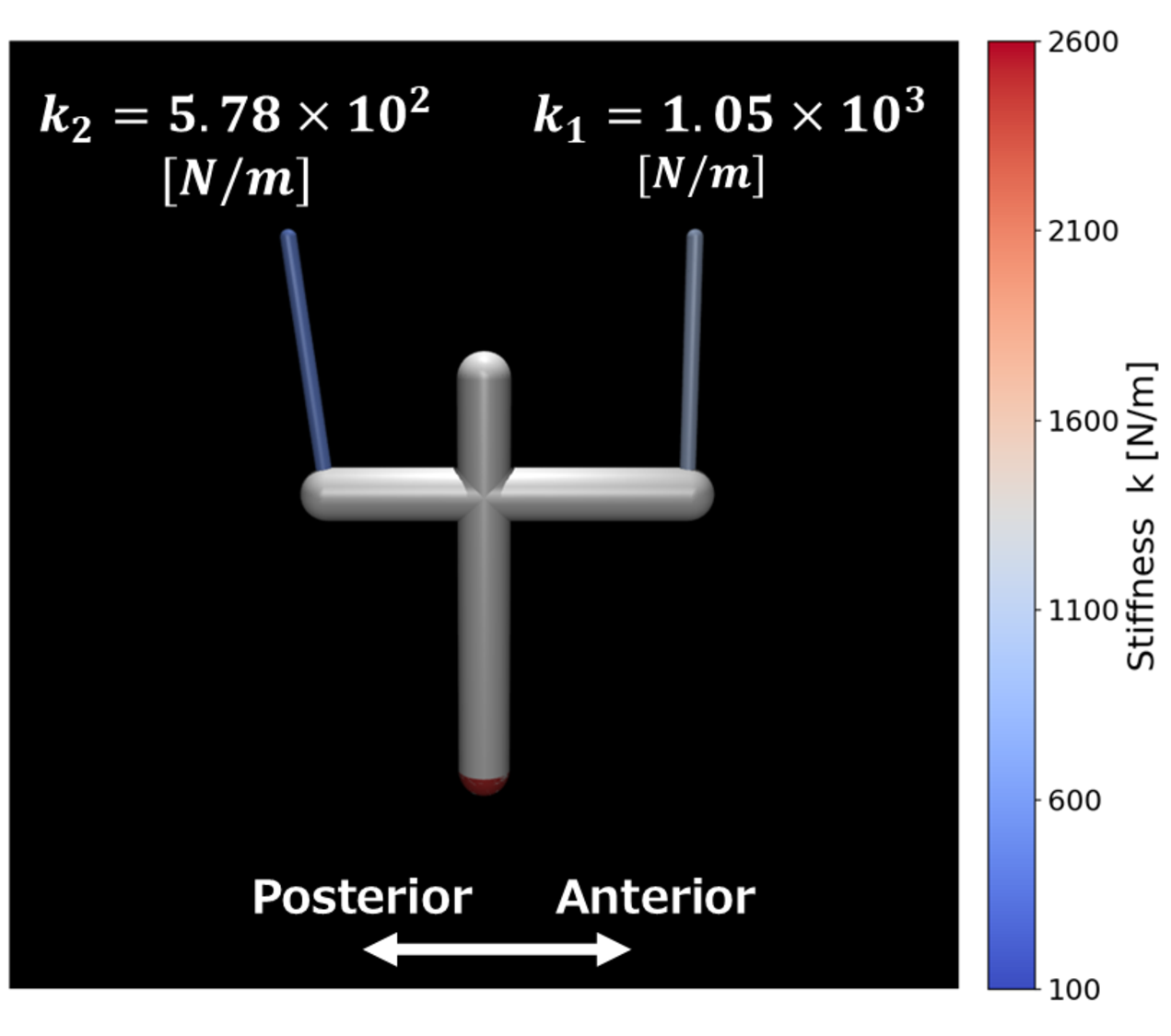}
        \caption{With slack.}
        \label{fig:B_body_structure_with_slack}
    \end{subfigure}
    \hfill
    \begin{subfigure}{0.48\linewidth}
        \centering
        \includegraphics[width=\linewidth]{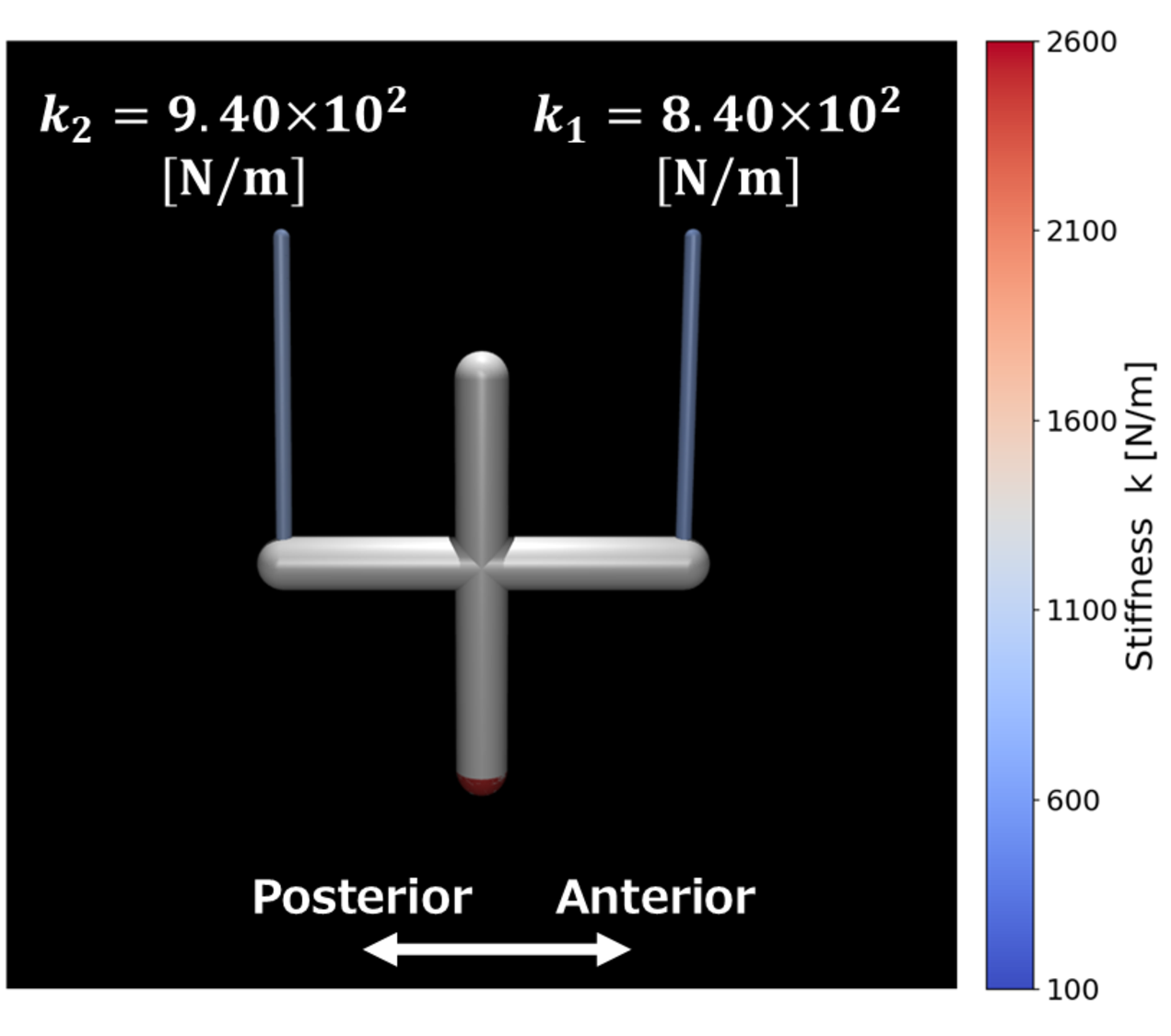}
        \caption{Without slack.}
        \label{fig:B_body_structure_without_slack}
    \end{subfigure}
    \caption{Optimized body structures for (B) asymmetric case, (a) with and (b) without muscle slack, where each tendon is colored by its spring stiffness. }
    \label{fig:B_optimized_structure}
\end{figure}

The interest of case (B) is to test our framework in a more expressive asymmetric design space, and to examine how an asymmetric body structure affects the stiffness modulation strategy observed in case (A).
To reduce the number of initial points, the initial $\bm \xi=\bm \xi_0$ was set so that the body structure was symmetric (i.e., $k_{1}=k_{2}=k_{0}$, $x_{o,1}=-x_{o,2}=x_{o,0}$, $x_{p,1}=-x_{p,2}=x_{p,0}$, and $z_{p}=z_{p,0}$). 
Then, $k_{0}$, $x_{o,0}$, $x_{p,0}$, and $z_{p,0}$ were sampled at 3 equally spaced points over their ranges. 
Fig.~\ref{fig:B_optimized_structure} and Table~\ref{tab:slack_comparison} show the optimized body structure. 
Comparing the two configurations, the optimized structure with muscle slack exhibits a markedly larger anterior-posterior asymmetry. 
With muscle slack, the anterior muscle has substantially higher stiffness than the posterior muscle, and its origin and insertion are located at larger coordinates.
In contrast, the structure without muscle slack is nearly symmetric: the anterior and posterior stiffnesses are comparable, and the coordinates of the two muscles differ by only a few percent.

\begin{figure}[t]
    \centering
    \includegraphics[width=0.65\columnwidth]{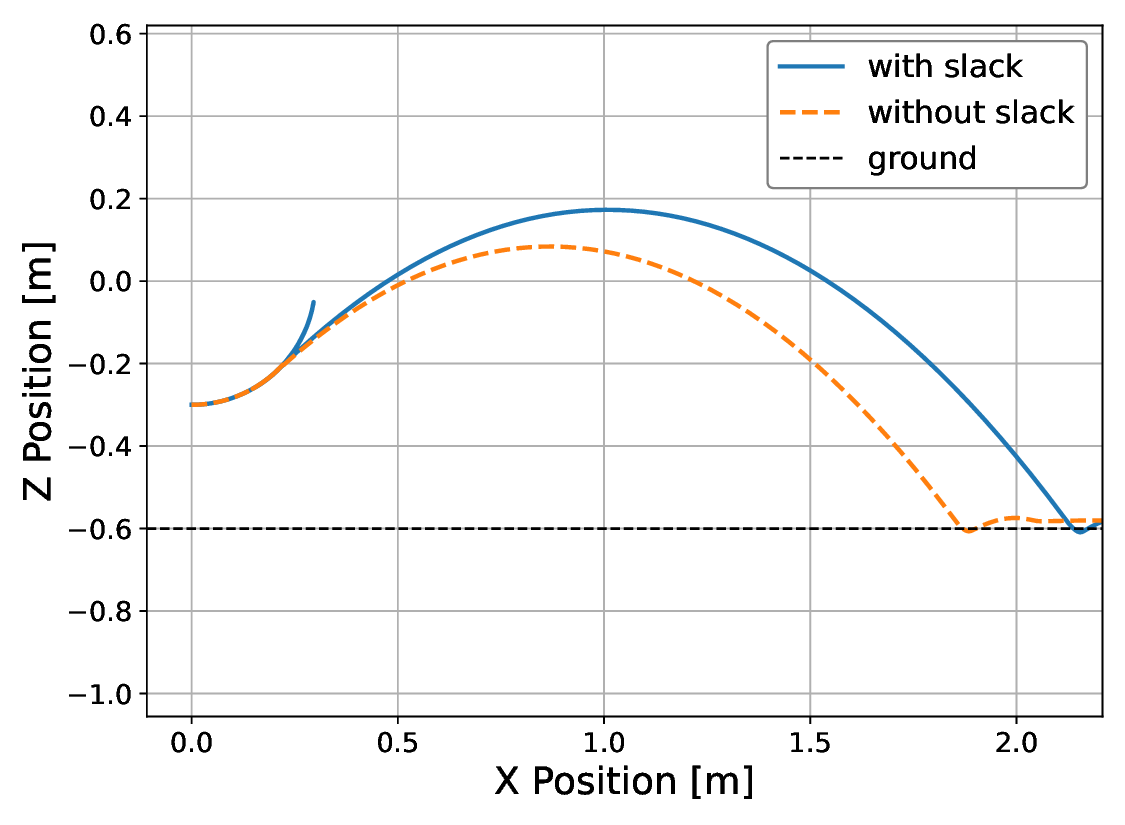}
    \caption{Ball trajectories of optimized solutions for (B) asymmetric case with and without muscle slack.
    Black dashed line shows ground height.
    Early part of each trajectory shows ball motion during preparatory back-and-forth movement.}
    \label{fig:B_ball}
\end{figure}

\begin{figure}[t]
    \centering
    \begin{subfigure}{0.48\linewidth}
        \centering
        \includegraphics[width=\linewidth]{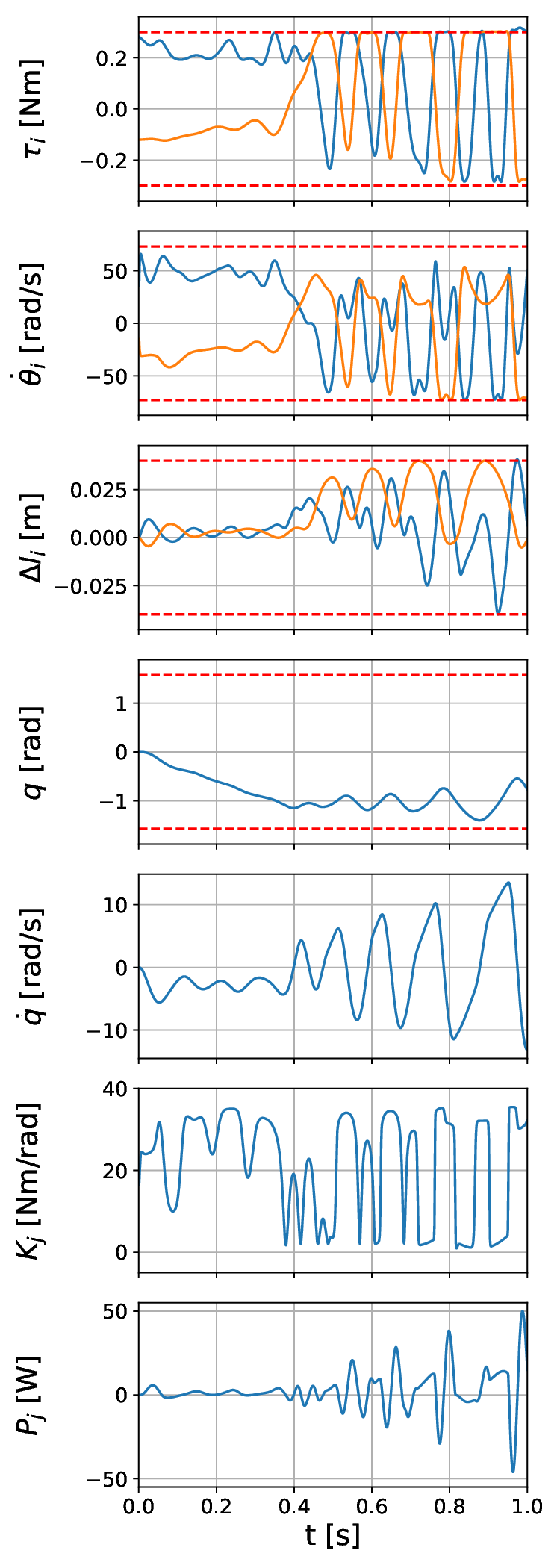}
        \caption{With slack.}
        \label{fig:B_time_series_with_slack}
    \end{subfigure}
    \begin{subfigure}{0.48\linewidth}
        \centering
        \includegraphics[width=\linewidth]{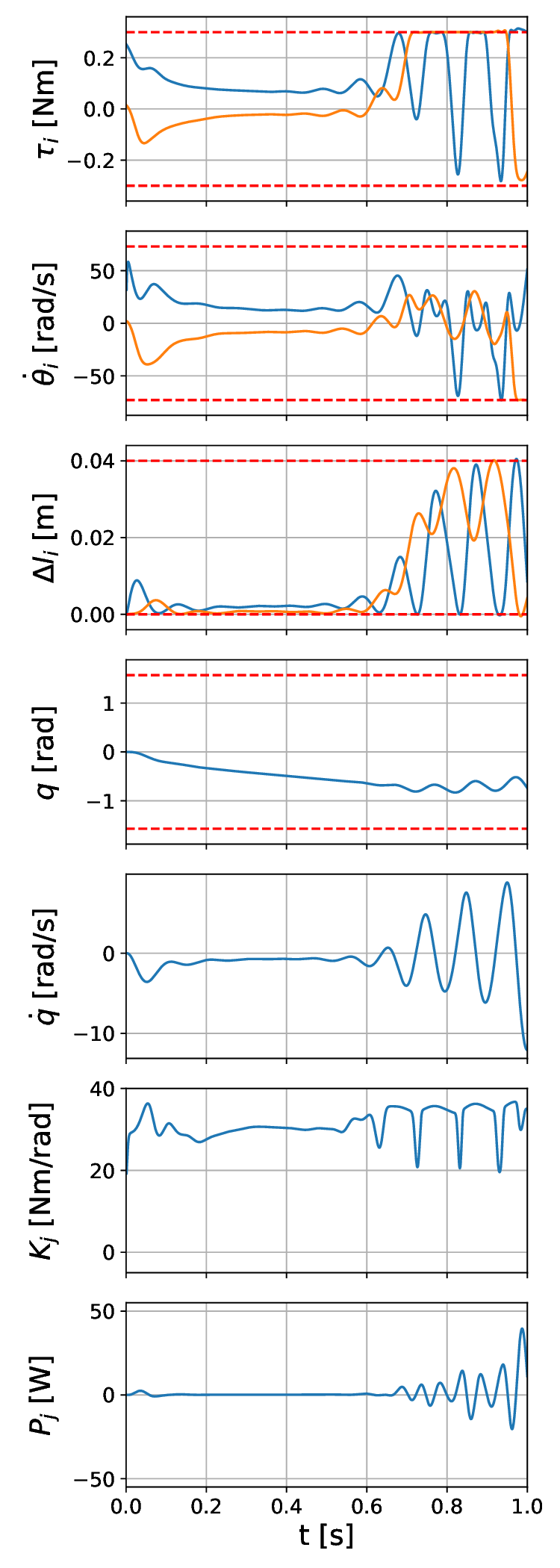}
        \caption{Without slack.}
        \label{fig:B_time_series_without_slack}
    \end{subfigure}
    \caption{Time-series data of optimized solutions for (B) asymmetric case, (a) with and (b) without muscle slack.
    Dashed lines indicate corresponding constraint bounds.
    In plot of $\tau_i$, $\dot \theta_i$, and $\Delta l_i$, blue and orange lines show muscle 1 and 2. }
    \label{fig:B_time_series}
\end{figure}

Fig.~\ref{fig:B_ball} shows the ball trajectories of the optimized solutions with and without muscle slack. 
From these trajectories, the throwing distance with muscle slack ($d=2.12\ \mathrm{[m]}$, $\bar J=-0.209$) was longer than that without muscle slack ($d=1.85\ \mathrm{[m]}$, $\bar J=-0.183$). 
This result shows that allowing muscle slack improved the throwing distance by $14.6\%$, which is higher than $5.0\%$ in the symmetric case (A). 
Fig.~\ref{fig:B_time_series} shows the time-series data of $\tau_i$, $\dot \theta_i$,  $\Delta l_i$, $q$, $\dot q$, $K_j$, and $P_j$ with and without muscle slack. 
$\tau_i$, $\dot \theta_i$, $q$, and $\Delta l_i$ almost satisfied their inequality conditions. 
Moreover, $K_j$ and $P_j$ exhibited the stiffness modulation strategy similar to the symmetric case (A). 
The modulation was repeated more frequently in case (B) than in case (A).
Consequently, the peak power with muscle slack ($P_j=50.0\ \mathrm{[W]}$) is higher than that without muscle slack ($P_j=39.0\ \mathrm{[W]}$).  

\section{Conclusion}
% In this work, we presented ``DiffSAM'', a differentiable simulator that models slack-enabled artificial muscles, and used it to co-design a musculoskeletal robot. 
% To the best of our knowledge, this is the first co-design framework in which muscle slack is permitted as a design freedom. 
% Although the cost function in Eq.~\eqref{eq:distance} specified only the throwing distance, the optimized solutions consistently exploited muscle slack. 
% The joint stiffness decreased when a muscle went slack and then increased markedly, storing elastic energy and transmitting it to the link with high power. 
% This strategy was not imposed by the formulation but emerged from it. 
% Moreover, the anterior-posterior asymmetric structure enhanced this stiffness modulation strategy and further improved the task performance.

In this study, we treated muscle slack as a design freedom in the co-design of musculoskeletal robots, rather than a non-smooth condition to be avoided. 
To enable gradient-based co-design while allowing slack transitions, we developed ``DiffSAM'', a differentiable simulator for slack-enabled artificial muscles. 
Although the cost function specified only the throwing distance, the optimized solutions exploited muscle slack to modulate the joint stiffness and improve task performance. 
The joint stiffness decreased when a muscle went slack and subsequently increased markedly, enabling elastic energy to be stored and released with high power. 
This strategy was not explicitly imposed by the formulation but emerged through the optimization.
Moreover, in a more expressive design space, an anterior-posterior asymmetric structure emerged and further enhanced this stiffness modulation.

Previous studies have focused on co-design of simple series elastic actuators, in which a spring and a motor are rigidly connected~\cite{nieto2019minimizing,vivas2023minimizing}.  
% Like our framework, the co-design reduced peak torque and energy consumption by exploiting elastic energy. 
In their framework, the EoM of the actuator is modeled as a linear mass-spring-damper system, and the EoM could be incorporated as constraints in a convex optimization problem~\cite{nieto2019minimizing}. 
Although the convexity of these formulations guarantees global optimality independent of initialization, these formulations are not applicable to musculoskeletal robots which intrinsically contain non-smoothness due to muscle slack. 
In contrast, our framework addresses musculoskeletal robots by utilizing the differentiable simulator ``DiffSAM''. 
Our framework mitigates the effect of local minima by multiple initializations of the body structure, especially for the asymmetric case (B).

The present study is limited to a 1-DoF antagonistic module in simulation. 
Validation on a real robot and extension to multi-DoF structures are left for future work.

\begin{table}[t]
  \centering
  \caption{Optimized body structures}
  \label{tab:slack_comparison}
  \begin{tabular}{lcc}
    \toprule
    Parameter & With muscle slack & Without muscle slack \\
    \midrule
    $k_1$   & $1.05\times10^{3}\ \mathrm{[N/m]}$ & $8.40\times10^{2}\ \mathrm{[N/m]}$ \\
    $k_2$   & $5.78\times10^{2}\ \mathrm{[N/m]}$ & $9.40\times10^{2}\ \mathrm{[N/m]}$ \\
    $x_{o,1}$ & $0.150\ \mathrm{[m]}$  & $0.150\ \mathrm{[m]}$  \\
    $x_{o,2}$ & $-0.139\ \mathrm{[m]}$ & $-0.142\ \mathrm{[m]}$ \\
    $x_{p,1}$ & $0.150\ \mathrm{[m]}$  & $0.150\ \mathrm{[m]}$  \\
    $x_{p,2}$ & $-0.116\ \mathrm{[m]}$ & $-0.147\ \mathrm{[m]}$ \\
    $z_p$     & $0.085\ \mathrm{[m]}$ & $0.137\ \mathrm{[m]}$  \\
    % \midrule
    % $d$       & $2.14\ \mathrm{[m]}$   & $1.85\ \mathrm{[m]}$   \\
    % $\bar{J}$     & $-0.212$ & $-0.183$ \\
    \bottomrule
  \end{tabular}
\end{table}

% In the human shoulder, the internal rotators which drive the arm forward (e.g., pectoralis major and subscapularis) are larger than the external rotators which drive the arm backward (e,g., teres minor and infraspinatus) \cite{langenderfer2004musculoskeletal}.
% % the anterior side is dominated by the well-developed pectoralis major, whereas the posterior side is supported by the muscles such as the infraspinatus. 
% Hence, the human shoulder exhibits an anterior-posterior asymmetric structure. 
% Our optimized structure also exhibits an anterior-posterior asymmetric structure, 
% although in our case it is realized through larger moment arms and higher stiffness of the anterior muscle. 
% This may suggest that when explosive tasks are performed in the anterior direction, muscle slack drives the anterior muscle to become more developed. 
% However, it should be noted that our musculoskeletal model differs from its human counterpart in that the bound of the motor power is fixed and the model has only 1-DoF in the sagittal plane. 
% Optimizing the bound of the motor power as well, and increasing the DoFs of both the links and the muscles, are left for future work. 

% ===== References =====
\bibliographystyle{IEEEtran}
\bibliography{reference}

\end{document}